\documentclass{article}

\usepackage{microtype}
\usepackage{graphicx}
\usepackage{subcaption}
\usepackage{booktabs} %

\usepackage{hyperref}

\usepackage[preprint]{icml2026}
\usepackage{hyperref}
\usepackage{url}
\usepackage{graphicx}   %
\usepackage{wrapfig}    %

\usepackage{algorithm}
\usepackage{bm}

\usepackage{listings}
\usepackage{xcolor}
\usepackage{booktabs}   %
\usepackage{mathtools}

\usepackage{multirow}
\usepackage{enumitem}
\usepackage{placeins} %

\newcommand{\ours}{SALSA}
\newcommand{\sg}{\operatorname{sg}}

\usepackage{amsmath}
\usepackage{amssymb}
\usepackage{mathtools}
\usepackage{amsthm}

\usepackage[capitalize,noabbrev]{cleveref}

\theoremstyle{plain}

\theoremstyle{definition}

\theoremstyle{remark}

\usepackage[disable,textsize=tiny]{todonotes}

\icmltitlerunning{SALSA: Selecting from a Library of Shared Dynamical Systems}

\begin{document}

\twocolumn[
  \icmltitle{Learning Self-Supervised Multimodal Health Time Series Representations by Selecting from a Library of Shared Dynamical Systems}

  \icmlsetsymbol{equal}{*}

  \begin{icmlauthorlist}
    \icmlauthor{Yenho Chen}{gt}
    \icmlauthor{Maxwell A. Xu}{goog}
    \icmlauthor{Christopher Rozell}{gt}
  \end{icmlauthorlist}

  \icmlaffiliation{gt}{Georgia Institute of Technology, Atlanta, GA, USA}
  \icmlaffiliation{goog}{Google}

  \icmlcorrespondingauthor{Yenho Chen}{yenho@gatech.edu}

  \icmlkeywords{Machine Learning, ICML}

  \vskip 0.3in
]

\printAffiliationsAndNotice{}  %

\begin{abstract}
Multimodal time-series contrastive learning is a promising approach for learning features that track health states across subjects from unlabeled continuous wearable recordings. 
Many clinical states of interest are defined by their temporal patterns that recur across subjects, or \emph{shared dynamics}.
However, existing methods are trained with an unstructured view-matching task that can be solved without modeling these dynamics.
As a result, these methods may fail to distinguish closely related states that differ in how they evolve and rely on subject-specific features that transfer poorly.
To address this gap, we introduce pretraining with SALSA (Selecting from A Library of Systems Across subjects), a structured contrastive learning task that explicitly models dynamical features shared across subjects.
We show that SALSA pretraining improves class separability and label efficiency over existing methods, and that encouraging shared dynamics improves transfer to unseen subjects.
SALSA embeddings also transfer to clinical seizure detection, detecting 95\% of tonic-clonic seizures with 12$\times$ fewer false alarms than comparably sensitive baselines in a simulated online evaluation.
\end{abstract}

\section{Introduction}
Modern wearable devices can now continuously record multiple streams of health signals that capture complementary physiological processes, producing large volumes of multimodal time series~\citep{narayanswamy2025scaling, xu2025lsm, abbaspourazad2023large}. These recordings make it possible to track how everyday behaviors such as activity, stress, and sleep shape our health~\citep{doherty2017large,thapa2026multimodal}. However, labeling this data can be expensive since domain experts must manually review long stretches of recordings, an effort that does not scale to the amount of data being collected. Self-supervised learning (SSL) addresses this by learning label-efficient features without labels, with contrastive learning (CL) among the most popular approaches for multimodal time series~\citep{haresamudram2022assessing,deldari2022beyond}.

In many wearable applications, the behaviors and health conditions of interest are defined by their multimodal dynamics, or how signals from all recording modalities evolve together over time~\citep{goldberger2002fractal, saggio2020taxonomy}. For example, tonic-clonic seizures and exercise can both involve rhythmic IMU and high-amplitude EEG, but differ in how these signals unfold depending on whether they are driven involuntarily by abnormal brain activity or by voluntary effort~\citep{fisher2005epileptic}. These dynamics can also vary across people, as each patient's seizures present differently. For a model to transfer to new people, it must capture the dynamics common to each health state rather than to each individual~\citep{saeb2017need}. An effective time-series pretraining strategy for multimodal wearables should therefore capture these \emph{shared dynamics} across people.

\begin{figure*}[t]
\centering
\includegraphics[width=\textwidth]{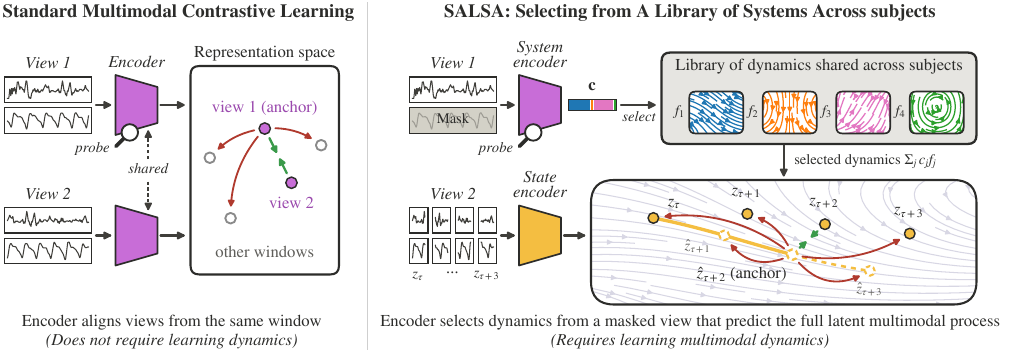}
\caption{\textbf{SALSA explicitly models multimodal dynamics.} Existing contrastive methods (left) match views of the same window (green) against other windows (red) through an unstructured projection head, a task that can be solved with non-dynamical features. In SALSA (right), the system encoder instead selects dynamics from a library shared across subjects using a masked view, forming a structured predictor of how the full view's latent states evolve. Each prediction, such as $\hat{\mathbf{z}}_{\tau+2}$, must match its true state (green) while remaining distinct from other states, including those of the same window (red). Since the system encoder affects the loss only through this selection, it is encouraged to capture how the signals evolve. 
Dashed and filled circles mark predicted and true states; green arrows pull positives together, and red arrows push negatives apart.
}
\label{fig:intro}
\end{figure*}

However, existing multimodal CL methods learn through a discriminative window-matching task, pulling together views of the same window while pushing apart views of other windows. 
Because views are compared through an unstructured projection head (Fig.~\ref{fig:intro}, left), nothing in this objective requires the model to represent how the signals evolve, so the task can be solved with non-dynamical shortcut features~\citep{robinson2021can}. 
Consequently, these models may inadvertently merge distinct health states that differ in their dynamics, which can lead to missed events or false alarms during monitoring.
In particular, methods that focus on cross-modal alignment~\citep{tian2020contrastive, deldari2022cocoa} may learn dynamics common to all modalities, but discard those within each modality, losing the benefit of having complementary signals. 
Methods that additionally learn information within each modality~\citep{liu2023focal, dufumier2025comm} may retain these dynamics, but their objectives do not distinguish them from non-dynamical, subject-specific features such as sensor placement, which do not reflect the underlying health state.

To address the limitations of standard multimodal CL, we introduce pretraining with {\bf SALSA}, a contrastive objective that explicitly models multimodal shared dynamics by \textbf{S}electing from \textbf{A} \textbf{L}ibrary of \textbf{S}ystems \textbf{A}cross subjects. 
Rather than contrasting window-level encodings through an unstructured projection head, SALSA uses a structured predictor in which the representation selects a dynamical system from a shared library to predict how the multimodal process evolves (Fig.~\ref{fig:intro}, right).
To train these dynamics, we predict each window's latent states from only a subset of modalities and form positive pairs with the true states over all modalities, using all other states in the batch as negatives, including those from the same window. 
To solve this task, the \ours{} representation must therefore capture within- and cross-modal dynamics that distinguish moments of a trajectory.
However, we find that this objective alone has two problems. 
First, different views of the same window can select different dynamics even though they arise from the same underlying system, making the representation sensitive to which modalities and segments each view observes.
We address this with a cross-view swapped prediction task that trains the selected dynamics to be consistent across views of a window. 
Second, the selected dynamics can become subject-specific, which can limit generalization to new subjects. 
We therefore add a subject prior on the swapped prediction targets that discourages each subject from concentrating on a small subset of the library, encouraging the dynamics to be shared across subjects.
We summarize our contributions:
\begin{itemize}[leftmargin=*, topsep=0pt, partopsep=0pt, itemsep=1pt, parsep=0pt]
    \item We introduce SALSA, a CL objective that explicitly models multimodal dynamics by using each window's representation to select dynamical systems from a library that predict how its multimodal latent process evolves.
    \item We propose a cross-view swapped prediction task that makes the selected dynamics consistent across different views of the same underlying system.
    \item We add a subject prior that adjusts the swapped prediction targets to favor dynamics shared across subjects over subject-specific ones, promoting transfer to new subjects.
    \item We show on four wearable datasets that, by modeling these shared dynamics, SALSA produces features that are more class-discriminative and label-efficient than those of prior methods. Furthermore, we show that SALSA transfers to clinical seizure detection on SeizeIT2, producing $12\times$ fewer false alarms than comparably sensitive baselines in a simulated online tonic-clonic evaluation.
\end{itemize}

\vspace{-2mm}
\section{Related Works}

\paragraph{Learning dynamical systems from health time series.}
Dynamical systems modeling aims to describe time series through a generative model $\mathbf{z}_{t+1} = f(\mathbf{z}_t; \boldsymbol{\theta}_t) + \boldsymbol{\epsilon}_t$, where $\mathbf{z}_t$ is the state at time $t$, $f$ is the system with time-varying parameters $\boldsymbol{\theta}_t$, and $\boldsymbol{\epsilon}_t$ is process noise.
For wearable data, $\boldsymbol{\theta}_t$ should change as behavior changes, recur when activities recur, and be shared across both modalities and subjects.
A natural way to reuse dynamics is to compose them from a library of components.
rSLDS~\citep{linderman2016recurrent} and dLDS~\citep{mudrik2024decomposed, chen2024probabilistic} switch between or mix linear systems from a shared library to reuse dynamics over time, but are designed for a single modality and do not share dynamics across subjects.
Multimodal models such as BRAID~\citep{vahidi2025braid} and DPAD~\citep{sani2024dissociative} capture joint dynamics of brain and behavior signals, but assume a single stationary system ($\boldsymbol{\theta}_t = \boldsymbol{\theta}$ for all $t$) that cannot change as behavior changes.
SALSA combines these strengths, learning a single library of multimodal components for the entire dataset that lets $\boldsymbol{\theta}$ change between windows and encouraging subjects to reuse the same components.

\vspace{-3.5mm}
\paragraph{Contrastive learning for multimodal time series.}
The features learned by multimodal CL depend crucially on how positive pairs are defined.
Most methods discriminate views of the same window from those of other windows, either by aligning modalities as positives, as in CLIP-style training~\citep{thapa2024looclip} and COCOA~\citep{deldari2022cocoa}, or by combining alignment with within-modality objectives, as in SLIP~\citep{mu2022slip} and FOCAL~\citep{liu2023focal}, to further capture information unique to each modality.
CoMM~\citep{dufumier2025comm} additionally captures synergy by contrasting views of the fused representation.
While these methods could learn shared dynamics, they are not required to, since windows can often be discriminated by non-dynamical shortcut features~\citep{robinson2021can}.
Some methods discourage these shortcuts by modeling temporal structure more directly.
CPC~\citep{oord2018representation} captures latent states rather than each window's dynamics in its representation, 
REBAR~\citep{xu2024rebar} matches recurring motifs without modeling their transitions, and PULSE~\citep{chen2025self} models dynamics but does not encourage them to be shared across subjects.
Importantly, these methods are limited to a single modality and cannot capture cross-modal dynamics.
SALSA extends structured prediction to multimodal time series in a learned latent space, with a subject prior that encourages the selected dynamics to be shared across subjects.

\vspace{-3mm}
\paragraph{Cross-subject generalization.}
Physiological signals can vary substantially across individuals, so models often degrade on new subjects~\citep{weiss2012impact, shoeb2010seizure}.
Common approaches either align each subject's data to a shared reference, as in Riemannian~\citep{zanini2017transfer} and Euclidean Alignment~\citep{he2019transfer}, or learn subject-invariant features adversarially~\citep{ozdenizci2020learning}.
However, alignment methods are designed for a single modality (e.g., EEG covariance matrices) and do not extend naturally to heterogeneous multimodal signals, while adversarial methods rely on class labels, which are unavailable during pretraining.
Rather than removing subject information directly, SALSA encourages subjects to reuse the same components of a shared library to model a fused multimodal latent process, which applies to any combination of modalities and requires only subject labels.

\begin{figure*}[t]
\centering
\includegraphics[width=\textwidth]{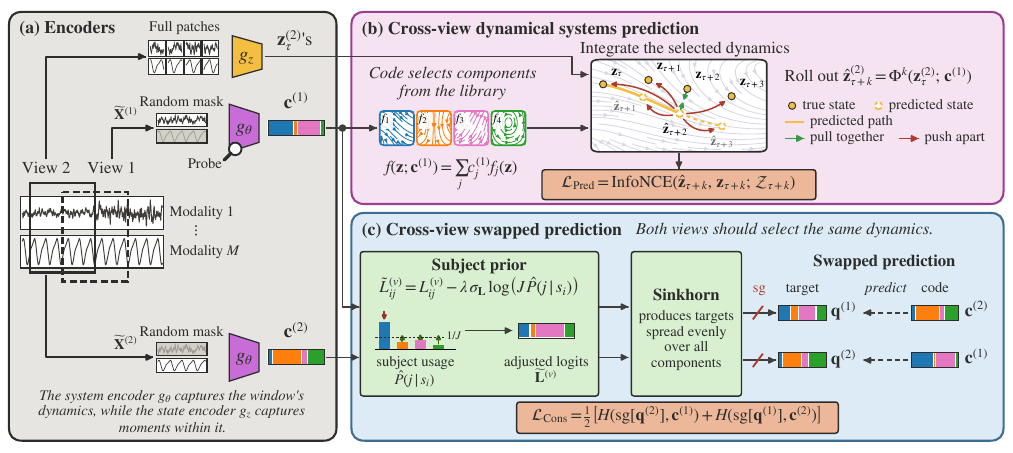}
\caption{\textbf{SALSA learns multimodal dynamics that are consistent across views and shared across subjects.}
\textbf{(a)}~The system encoder $g_\theta$ maps a masked view to a code over a shared library of components, playing the role of $\boldsymbol{\theta}_i$ in Eq.~\eqref{eq:gen}, while the state encoder $g_z$ fuses all modalities of each patch into a latent state.
\textbf{(b)}~In the structured predictor, the code from view~1 selects components that roll out view~2's latent states, which the contrastive loss scores against other states, including those of the same window.
\textbf{(c)}~We encourage both views to select the same dynamics by training each view's code to predict the other's Sinkhorn-balanced target. The subject prior adjusts these targets so that all subjects reuse the same components.
}
\label{fig:method}
\end{figure*}

\vspace{-2mm}
\section{Method}
\label{sec:method}
We now present how \ours{} defines a structured predictor to learn shared dynamics from unlabeled data.

\paragraph{Problem formulation.}
We begin by formalizing dynamics with a generative model.
Let $\mathbf{X} = (\mathbf{X}_{[1]}, \ldots, \mathbf{X}_{[M]})$ be a window of $M$ synchronized modalities, where each modality $\mathbf{X}_{[m]} \in \mathbb{R}^{T \times C_m}$ has $T$ time steps and $C_m$ channels.
A window can be divided into $P$ consecutive patches $\mathbf{X}_\tau = \mathbf{X}_{(\tau-1)r \,:\, (\tau-1)r + w}$ of length $w$ and stride $r$, where $\mathbf{X}_{[m],\tau}$ denotes modality $m$ of patch $\tau$.
For notational simplicity, we write all modalities at a common sampling rate, but in practice each modality keeps its native rate and align patches in time.
Given a batch of $B$ windows indexed by $i$ with subject labels $s_i$, we model each window as generated by a latent dynamical system (omitting $i$ when clear),
\begin{equation}
  \underbrace{\mathbf{z}_{\tau+1} = f(\mathbf{z}_\tau; \boldsymbol{\theta}_i) + \boldsymbol{\epsilon}_\tau}_{\text{latent dynamical process}}, \qquad
  \underbrace{\mathbf{X}_{[m],\tau} = o_m(\mathbf{z}_\tau) + \boldsymbol{\nu}_{m,\tau}}_{\text{modality-specific observation process}},
  \label{eq:gen}
\end{equation}
for $m = 1, \ldots, M$.
Here, $\mathbf{z}_\tau$ is a latent state shared by all modalities and evolves under the dynamical system $f(\cdot\,;\boldsymbol{\theta}_i)$ of window $i$.
Each modality observes this state through $o_m$, with process and observation noise $\boldsymbol{\epsilon}_\tau$ and $\boldsymbol{\nu}_{m,\tau}$.
In our model, $\boldsymbol{\theta}_i$ describes the dynamics of the multimodal process in window $i$, so a representation that captures it can distinguish behaviors and health states defined by their dynamics.
We say the dynamics are \emph{shared} across subjects when $\boldsymbol{\theta}_i$ depends on the class label $y_i$ but not on its subject $s_i$, $p(\boldsymbol{\theta}_i \mid y_i, s_i) = p(\boldsymbol{\theta}_i \mid y_i)$.
A representation that captures shared dynamics can then transfer to new subjects.

\subsection{Cross-View Dynamical Systems Prediction}
Eq.~\eqref{eq:gen} specifies the structure a representation of $\boldsymbol{\theta}_i$ should reflect.
We build this structure into a predictor that selects dynamical systems from a shared library, and train it with a CL task that requires within- and cross-modal dynamics.

\paragraph{Architecture.}
An unstructured predictor can use the representation in any way that reduces the loss (Fig.~\ref{fig:intro}, left), so the representation may not behave like $\boldsymbol{\theta}_i$.
We instead design the predictor to match the structure of Eq.~\eqref{eq:gen} so that the representation plays the same role as $\boldsymbol{\theta}_i$ does in the generative model.

First, since $\boldsymbol{\theta}_i$ appears only in the latent transition, we model the dynamics entirely in latent space without reconstruction.
Second, since $\mathbf{z}_\tau$ changes at every patch while $\boldsymbol{\theta}_i$ is fixed for the whole window, we encode them separately with a \emph{state encoder} $g_z$ and a \emph{system encoder} $g_\theta$ (Fig.~\ref{fig:method}a),
\begin{equation}
  \mathbf{z}_\tau = g_z(\mathbf{X}_\tau) \in \mathbb{S}^{d_z-1}, \qquad
  \boldsymbol{\theta} = g_\theta(\mathbf{X}) \in \mathbb{R}^{d_\theta}.
\end{equation}
Here, $g_z$ embeds each modality with a 1-layer CNN, fuses the embeddings with a 1-layer transformer, and normalizes the result onto the unit sphere.
We keep $g_z$ shallow so that states carry only local information and to encourage $\boldsymbol{\theta}$ to capture long-term dynamics.
We define $g_\theta = h_p \circ h_e$, where the backbone $h_e$ applies a dilated CNN encoder~\citep{yue2022ts2vec} to each modality and fuses the outputs with a 1-layer transformer, and $h_p$ is a 3-layer MLP projection head.
Following standard CL~\citep{chen2020simple}, the backbone output serves as the downstream representation.

Third, for dynamics to be shared, each window's system should be built from components reused across windows and subjects.
We therefore use $\boldsymbol{\theta}$ to compute a \emph{code} $\mathbf{c}$ that softly selects from a shared library of $J$ such components $f_j$ (Fig.~\ref{fig:method}b) and evaluate the mixture at the state $\mathbf{z}_\tau$,
\begin{equation}
  \mathbf{c} = \operatorname{softmax}(\mathbf{W}\boldsymbol{\theta} + \mathbf{b}), \quad
  f(\mathbf{z}_\tau;\mathbf{c}) = \textstyle\sum_{j} c_j\, f_j(\mathbf{z}_\tau),
  \label{eq:code}
\end{equation}
where each component $f_j(\mathbf{z}) = (\mathbf{I} - \mathbf{z}\mathbf{z}^\top)\,\phi_j(\mathbf{z})$ defines a dynamical system on the sphere by projecting the $j$-th output of a shared MLP $\phi$ onto the tangent space at $\mathbf{z}$.
Unlike a predictor on the concatenation $[\boldsymbol{\theta}, \mathbf{z}_\tau]$, which may learn to ignore $\boldsymbol{\theta}$, the library structurally separates their roles so that $\boldsymbol{\theta}$ can affect predictions only by determining which components are applied at $\mathbf{z}_\tau$.
The library also gives the selected dynamics a discrete structure, which we later use to enforce consistency across views and sharing across subjects.
We integrate with Euler steps projected back onto the sphere,
\begin{equation}
  \hat{\mathbf{z}}_{\tau+1} = \operatorname{Normalize}\big(\mathbf{z}_\tau + \eta\,\tilde{f}(\mathbf{z}_\tau;\mathbf{c})\big),
\end{equation}
with step size $\eta$ and normalized vector field $\tilde{f} = f/\|f\|$.
Our structured predictor is the $k$-step rollout $\Phi^{k}(\,\cdot\,;\mathbf{c})$, which iterates this update with $\mathbf{c}$ fixed so that each window follows a single autonomous system as in Eq.~\eqref{eq:gen}.

\paragraph{Cross-view contrastive prediction.}
We train the structured predictor so that the selected dynamics generalize beyond the states and modalities they were computed from.
This follows dynamical systems modeling, where a system ideally describes the dynamics across the state space, not just along its observed trajectory~\citep{strogatz2024nonlinear, lennart1999system}
To do so, 
we construct two random crops $\mathbf{X}^{(1)}, \mathbf{X}^{(2)}$ of each window, which share $\boldsymbol{\theta}_i$ but cover different intervals (Fig.~\ref{fig:method}a).
To also capture cross-modal dynamics, we compute each code $\mathbf{c}^{(v)}$ from $\boldsymbol{\theta}^{(v)} = g_\theta(\tilde{\mathbf{X}}^{(v)})$, where the masked view $\tilde{\mathbf{X}}^{(v)}$ drops a random subset of modalities.
The code from masked view~1 then rolls out the latent states of the unmasked view~2 from a random start patch $\tau$ to get the multi-step prediction (Fig.~\ref{fig:method}b),
\begin{equation}
  \hat{\mathbf{z}}^{(2)}_{\tau+k} = \Phi^{k}\big(\mathbf{z}^{(2)}_{\tau};\mathbf{c}^{(1)}\big), \qquad 1 \le k \le k_{\max}.
  \label{eq:rollout}
\end{equation}
Since the true states are themselves learned, we train these predictions contrastively to avoid collapse.
Each prediction forms a positive pair with its true state $\mathbf{z}^{(2)}_{\tau+k}$, computed from all modalities, and forms a set of negative pairs $\mathcal{N}_{\tau+k}$ with the other true and predicted states in the batch, including those from the same window.
This gives the predictive InfoNCE objective,
\begin{equation}
  \mathcal{L}_{\text{Pred}} = -\,\mathbb{E}_{i,\tau,k}\left[\log \frac{\exp\big(\hat{\mathbf{z}}^{(2)\top}_{\tau+k}\mathbf{z}^{(2)}_{\tau+k}/\beta\big)}{\sum_{\mathbf{z}' \in \mathcal{Z}_{\tau+k}} \exp\big(\hat{\mathbf{z}}^{(2)\top}_{\tau+k}\mathbf{z}'/\beta\big)}\right],
\end{equation}
where $\mathcal{Z}_{\tau+k} = \{\mathbf{z}^{(2)}_{\tau+k}\} \cup \mathcal{N}_{\tau+k}$ is the candidate set and $\beta > 0$ is a temperature.
The expectation averages over windows $i$ and samples start patches $\tau$ and horizons $k$ with $\tau + k \le P$.

Because of the structured predictor, $\boldsymbol{\theta}$ can affect $\mathcal{L}_{\text{Pred}}$ only through the dynamics selected by its $\mathbf{c}$. This shapes the learned representation in two important ways.
First, because $\mathbf{c}$ is computed from one masked crop but must predict the states of another crop over all modalities, the selected dynamics must generalize to states and modalities the code never observed.
Second, because negatives include other states of the same window (red arrows in Fig.~\ref{fig:intro}), the selected dynamics must distinguish each true state from other moments of the window, so features that are constant across the window cannot alone reduce the loss.
$\mathcal{L}_{\text{Pred}}$ thus encourages the representation to capture how the underlying system $\boldsymbol{\theta}_i$ in Eq.~\eqref{eq:gen} evolves the state across time and modalities.

\vspace{-3mm}
\subsection{Cross-View Swapped Prediction}
Since views generated from the same window share $\boldsymbol{\theta}_i$ in Eq.~\eqref{eq:gen}, they should select the same dynamics regardless of which segments and modalities each observes.
However, $\mathcal{L}_{\text{Pred}}$ alone does not enforce this.
Since many codes can produce similar predictions, two views of a window may select different codes that predict equally well, so the representation can be sensitive to how a window was viewed rather than the system that generated it.
To mitigate this, we add an objective that trains the codes of both views to agree.

Directly matching $\mathbf{c}^{(1)}_i$ and $\mathbf{c}^{(2)}_i$ admits a trivial solution in which every window selects the same mixture, so the codes agree but carry no information about the window.
We avoid this by adapting swapped prediction from SwAV~\citep{caron2020unsupervised}, training each view's code to predict a target computed from the other view, with targets constrained to use the library evenly across the batch.
Unlike SwAV, we do not need separate prototypes, since the library's components already serve that role.
Specifically, let $\mathbf{L}^{(v)} \in \mathbb{R}^{B \times J}$ stack the code logits $\mathbf{W}\boldsymbol{\theta}^{(v)}_i + \mathbf{b}$ from Eq.~\eqref{eq:code}.
We compute targets $\mathbf{Q}^{(v)}$ by normalizing $\exp(\mathbf{L}^{(v)}/\varepsilon)$ with Sinkhorn-Knopp iterations~\citep{cuturi2013sinkhorn} so that each row sums to one and each column sums to $B/J$.
Each row $\mathbf{q}^{(v)}_i \in \Delta^{J-1}$ is the target produced from window $i$, similar to its own code but adjusted to meet the column constraint, which spreads the batch evenly across components.
To make the selected dynamics consistent across views, we train each view's code to predict the other's target (Fig.~\ref{fig:method}c, right), giving the consistency loss,
\begin{equation}
  \mathcal{L}_{\text{Cons}} = \tfrac{1}{2}\,\mathbb{E}_i\Big[H\big(\sg[\mathbf{q}^{(2)}_i], \mathbf{c}^{(1)}_i\big) + H\big(\sg[\mathbf{q}^{(1)}_i], \mathbf{c}^{(2)}_i\big)\Big],
\end{equation}
where $H(\mathbf{q}, \mathbf{c}) = -\sum_{j} q_j \log c_j$ is the cross-entropy and $\sg[\cdot]$ stops gradients through the targets.
Because the targets are balanced across the batch, the views cannot agree by collapsing onto the same mixture and must select dynamics that distinguish their window from others.
$\mathcal{L}_{\text{Cons}}$ thus complements $\mathcal{L}_{\text{Pred}}$ by encouraging all views of a window to share a single $\boldsymbol{\theta}_i$, which prediction alone cannot do.

\vspace{-3mm}
\subsection{Sharing Dynamics Across Subjects}
\label{sec:subject}
For the dynamics to be shared across subjects, $\boldsymbol{\theta}_i$ should depend on the class $y_i$ of a window but not on its subject $s_i$.
However, $\mathcal{L}_{\text{Pred}}$ and $\mathcal{L}_{\text{Cons}}$ can also select subject-specific dynamics, such as each person's own variation of performing an activity, since these are also consistent across views.
We cannot separate these from class-specific dynamics directly, since $y_i$ is unavailable during pretraining.
Instead, we introduce a \emph{subject prior} (Fig.~\ref{fig:method}c, left) that adjusts the swapped prediction targets using only $s_i$ to encourage all subjects to reuse the same components,
\begin{equation}
  \tilde{L}^{(v)}_{ij} = L^{(v)}_{ij} - \lambda\,\sigma_{\mathbf{L}}\,\log\big(J\,\hat{P}(j \mid s_i)\big),
  \label{eq:prior}
\end{equation}
where $\hat{P}(j \mid s)$ is subject $s$'s average usage of component $j$, $\lambda \ge 0$ sets the prior's strength, and the logit standard deviation $\sigma_{\mathbf{L}}$ keeps the effect of $\lambda$ consistent as the logits change scale during training.
We estimate $\hat{P}$ and $\sigma_{\mathbf{L}}$ empirically as exponential moving averages over the previous batches.

Note that the ratio $J\,\hat{P}(j \mid s_i) = \hat{P}(j \mid s_i) / (1/J)$ compares each subject's usage to uniform, so the prior lowers the logits of overused components and raises those of underused ones before the Sinkhorn targets are computed.
Then by training each code to predict these adjusted targets during swapped prediction, we encourage the same components to recur across subjects.
This pulls every subject toward the same uniform usage, so a window's selected components no longer reveal its subject. Since this adjustment is shared by all of a subject's windows, each window can still select components by class, encouraging $p(\boldsymbol{\theta}_i \mid y_i, s_i) = p(\boldsymbol{\theta}_i \mid y_i)$ without access to $y_i$.

Our full \ours{} objective is therefore
\begin{equation}
  \mathcal{L}_{\text{total}} = \mathcal{L}_{\text{Pred}} + \mathcal{L}_{\text{Cons}}(\lambda),
  \label{eq:total}
\end{equation}
where $\mathcal{L}_{\text{Cons}}(\lambda)$ uses the adjusted targets.
We weight both terms equally, which we found sufficient in practice.

\begin{table*}[htbp]
\centering
\caption{Linear-probe on frozen pretrained embeddings, Mean $\pm$ std over 5 subject-wise folds.}
\label{tab:probe}
\setlength{\tabcolsep}{3pt}
\renewcommand{\arraystretch}{0.85} %
\resizebox{\textwidth}{!}{%
\begin{tabular}{lcccccccccccc}
\toprule
 & \multicolumn{3}{c}{HARMES} & \multicolumn{3}{c}{Stress-Exercise} & \multicolumn{3}{c}{Wearanize+} & \multicolumn{3}{c}{SeizeIT2} \\
\cmidrule(lr){2-4} \cmidrule(lr){5-7} \cmidrule(lr){8-10} \cmidrule(lr){11-13}
Model & Bal Acc & AUROC & F1 & Bal Acc & AUROC & F1 & Bal Acc & AUROC & F1 & Bal Acc & AUROC & F1 \\
\midrule
Supervised & \underline{84.4}{\scriptsize$\pm$2.5} & \underline{99.1}{\scriptsize$\pm$0.3} & \underline{83.9}{\scriptsize$\pm$2.7} & \underline{58.1}{\scriptsize$\pm$4.6} & 86.5{\scriptsize$\pm$1.8} & \underline{54.4}{\scriptsize$\pm$4.2} & \underline{57.4}{\scriptsize$\pm$3.9} & \underline{84.9}{\scriptsize$\pm$3.1} & \textbf{54.1}{\scriptsize$\pm$4.7} & \underline{71.9}{\scriptsize$\pm$2.3} & 77.8{\scriptsize$\pm$5.0} & \underline{61.0}{\scriptsize$\pm$3.3} \\
\midrule
CroSSL & 73.2{\scriptsize$\pm$2.9} & 97.4{\scriptsize$\pm$0.5} & 71.8{\scriptsize$\pm$3.4} & 54.2{\scriptsize$\pm$5.1} & 81.3{\scriptsize$\pm$3.6} & 50.3{\scriptsize$\pm$4.6} & 51.1{\scriptsize$\pm$2.7} & 80.3{\scriptsize$\pm$2.6} & 47.2{\scriptsize$\pm$3.4} & 69.9{\scriptsize$\pm$6.1} & 76.5{\scriptsize$\pm$7.2} & 56.5{\scriptsize$\pm$3.2} \\
COCOA & 72.5{\scriptsize$\pm$3.3} & 97.3{\scriptsize$\pm$0.7} & 71.6{\scriptsize$\pm$3.6} & 48.9{\scriptsize$\pm$3.3} & 75.2{\scriptsize$\pm$4.0} & 46.7{\scriptsize$\pm$2.9} & 45.7{\scriptsize$\pm$2.1} & 76.2{\scriptsize$\pm$1.9} & 41.9{\scriptsize$\pm$2.3} & 66.4{\scriptsize$\pm$4.1} & 73.0{\scriptsize$\pm$4.8} & 53.0{\scriptsize$\pm$2.0} \\
Pairwise CLIP & 76.7{\scriptsize$\pm$2.2} & 98.2{\scriptsize$\pm$0.5} & 75.9{\scriptsize$\pm$2.5} & 54.4{\scriptsize$\pm$3.7} & 81.6{\scriptsize$\pm$4.0} & 52.0{\scriptsize$\pm$3.5} & 48.1{\scriptsize$\pm$2.6} & 78.4{\scriptsize$\pm$2.1} & 44.5{\scriptsize$\pm$3.2} & 68.3{\scriptsize$\pm$4.8} & 74.8{\scriptsize$\pm$6.8} & 53.7{\scriptsize$\pm$3.5} \\
LOO-CLIP & 75.5{\scriptsize$\pm$2.5} & 98.0{\scriptsize$\pm$0.6} & 74.9{\scriptsize$\pm$2.6} & 56.3{\scriptsize$\pm$3.4} & 82.5{\scriptsize$\pm$2.8} & 53.7{\scriptsize$\pm$3.5} & 48.5{\scriptsize$\pm$2.6} & 78.9{\scriptsize$\pm$1.9} & 44.8{\scriptsize$\pm$3.2} & 64.7{\scriptsize$\pm$4.1} & 71.3{\scriptsize$\pm$5.2} & 51.0{\scriptsize$\pm$4.2} \\
SLIP & 77.1{\scriptsize$\pm$2.5} & 98.2{\scriptsize$\pm$0.5} & 76.5{\scriptsize$\pm$2.8} & 57.2{\scriptsize$\pm$4.8} & 85.1{\scriptsize$\pm$2.3} & 53.9{\scriptsize$\pm$5.5} & 51.4{\scriptsize$\pm$3.3} & 80.5{\scriptsize$\pm$2.7} & 47.2{\scriptsize$\pm$4.0} & 70.9{\scriptsize$\pm$6.1} & 78.4{\scriptsize$\pm$6.8} & 57.5{\scriptsize$\pm$2.4} \\
FOCAL & 64.7{\scriptsize$\pm$2.0} & 95.2{\scriptsize$\pm$0.7} & 63.3{\scriptsize$\pm$2.4} & 54.1{\scriptsize$\pm$4.5} & 83.1{\scriptsize$\pm$2.9} & 51.2{\scriptsize$\pm$4.5} & 41.0{\scriptsize$\pm$1.6} & 72.0{\scriptsize$\pm$1.5} & 36.9{\scriptsize$\pm$2.2} & 67.6{\scriptsize$\pm$3.4} & 74.2{\scriptsize$\pm$4.6} & 55.1{\scriptsize$\pm$3.5} \\
CoMM & 81.7{\scriptsize$\pm$1.5} & 99.0{\scriptsize$\pm$0.3} & 81.2{\scriptsize$\pm$1.8} & 57.7{\scriptsize$\pm$3.9} & \underline{86.7}{\scriptsize$\pm$2.2} & 53.7{\scriptsize$\pm$4.1} & 53.6{\scriptsize$\pm$4.4} & 82.3{\scriptsize$\pm$3.3} & 49.7{\scriptsize$\pm$5.2} & 71.2{\scriptsize$\pm$3.9} & \underline{79.1}{\scriptsize$\pm$4.8} & 56.4{\scriptsize$\pm$3.3} \\
\midrule
SALSA (Ours) & \textbf{87.9}{\scriptsize$\pm$1.5} & \textbf{99.6}{\scriptsize$\pm$0.2} & \textbf{87.6}{\scriptsize$\pm$1.5} & \textbf{60.5}{\scriptsize$\pm$3.3} & \textbf{88.0}{\scriptsize$\pm$1.4} & \textbf{56.4}{\scriptsize$\pm$4.9} & \textbf{57.8}{\scriptsize$\pm$2.8} & \textbf{85.4}{\scriptsize$\pm$2.0} & \underline{53.7}{\scriptsize$\pm$3.4} & \textbf{75.0}{\scriptsize$\pm$4.6} & \textbf{81.4}{\scriptsize$\pm$6.9} & \textbf{62.4}{\scriptsize$\pm$2.8} \\
\bottomrule
\end{tabular}
}
\vspace{-3mm} %
\end{table*}

\begin{figure*}[htbp]
\centering
\includegraphics[width=\textwidth,trim={0 6pt 0 0},clip]{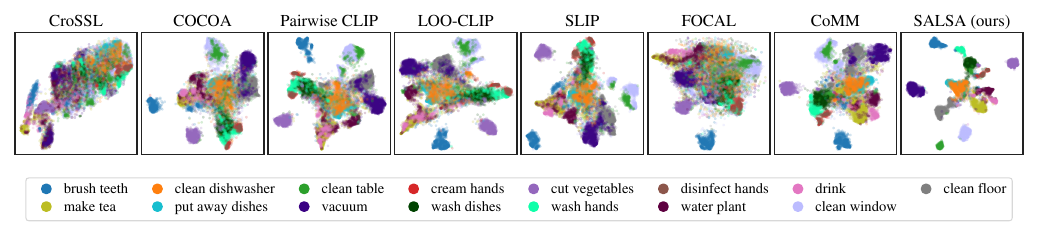}
\vspace{-4mm} %
\caption{t-SNE on learned HARMES representation. Baselines fail to clearly separate similar activities such as \emph{clean table} and \emph{clean window}, which involve similar wiping motions, whereas SALSA separates them into distinct clusters by pretraining with dynamics.}
\label{fig:tsne}
\vspace{-2mm} %
\end{figure*}

\vspace{-2mm}
\section{Experiments}
\label{sec:experiments}

\paragraph{Data.}
We evaluate our pretraining approach on four multimodal health wearable datasets: HARMES \citep{burchard2026harmes}, where wrist-worn IMU and audio signals are used to classify 15 household activities; Stress-Exercise \citep{hongn2025wearable}, where accelerometer, PPG, EDA, and skin temperature signals from a wristband are used to distinguish four states of rest, stress, and exercise; Wearanize+ \citep{sikder2026wearanize+}, where EEG and PPG are used to classify five sleep stages in at-home recordings; and SeizeIT2 \citep{bhagubai2025seizeit2}, where behind-the-ear EEG, ECG, and head- and chest-worn IMUs are used in a binary seizure classification.

\paragraph{Baselines.}
We compare against 7 multimodal time-series SSL methods: four that focus only on cross-modal alignment, COCOA \citep{deldari2022cocoa}, LOO-CLIP \citep{thapa2024looclip}, Pairwise CLIP \citep{radford2021clip, tian2020contrastive}, and CroSSL \citep{deldari2024crossl}, and three that also capture unique or synergistic information, SLIP \citep{mu2022slip}, FOCAL \citep{liu2023focal}, and CoMM \citep{dufumier2025comm}. We also include a fully supervised baseline. All methods share the same backbone, a dilated convolutional encoder for each modality followed by a 1-layer transformer fusion for methods that require fused modalities, so that performance differences reflect the pretraining rather than the architecture.

\vspace{-3mm}
\subsection{Linear Probe}
\label{sec:linear_probe}
To assess whether each pretraining objective learns class-discriminative features, we train logistic regression on frozen embeddings and report balanced accuracy, AUROC, and macro F1 over 5 subject-wise cross-validation folds.
Table~\ref{tab:probe} shows that \ours{} achieves the best scores on 11 of 12 metrics.
Its largest gains are over the cross-modal alignment methods (COCOA, Pairwise CLIP, LOO-CLIP, and CroSSL), suggesting that the within-modality dynamics they discard are critical for health monitoring.
It also outperforms methods that retain within-modality information (SLIP, FOCAL, and CoMM), indicating that explicitly modeling shared dynamics is an effective pretraining target.
Qualitatively, on HARMES (Fig.~\ref{fig:tsne}), \ours{} is the only method that clearly separates closely related activities, such as cleaning the table and cleaning windows, or washing hands, disinfecting hands, and washing dishes.
We hypothesize that these activities share many non-dynamical features such as motion intensity but differ in how the motion evolves over time, which \ours{}'s objective learns to discriminate.

\begin{figure*}[t]
\centering
\includegraphics[width=\textwidth]{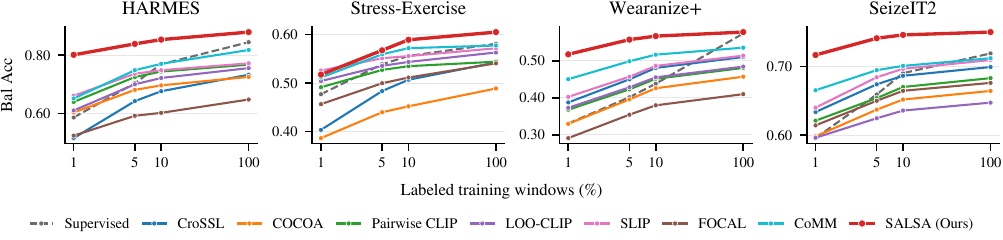}
\caption{\textbf{Label efficiency.} \ours{} leads at nearly every label fraction, with the largest gains in low-label regimes. We report class-balanced linear probes on frozen embeddings of labeled windows, averaged over 10 random label subsets per subject-wise fold.}
\label{fig:label_efficiency}
\vspace{-2mm} %
\end{figure*}

\vspace{-3mm}
\subsection{Label Efficiency}
We also train linear probes on 1\%, 5\%, and 10\% of the labeled training windows, sampled equally across classes, and report balanced accuracy averaged over 10 random label subsets per fold.
Fig.~\ref{fig:label_efficiency} shows that \ours{} achieves the highest balanced accuracy at nearly every label fraction, with the largest advantage at 1\% of labels, where it outperforms the strongest baseline by $\sim$14 points on HARMES and $\sim$7 points on Wearanize+.
On SeizeIT2, \ours{} with only 1\% of labels matches both the best baseline and the supervised model trained on all labels, whereas supervised training on 1\% of labels falls below most SSL methods.
These results suggest that \ours{}'s features are already well aligned with the health states of interest, consistent with our hypothesis that pretraining towards shared dynamics yields representations that transfer effectively across subjects.

\vspace{-3mm}
\subsection{Wearable Tonic-Clonic Seizure Detection}
\label{sec:sz_tc}

Next, we test whether \ours{} embeddings transfer to the clinically meaningful task of online wearable detection of tonic-clonic seizures, the main risk factor for sudden unexpected death in epilepsy (SUDEP)~\citep{harden2017practice} and the seizure type that the ILAE-IFCN clinical guideline recommends developing wearable alarms for~\citep{beniczky2021automated}. Because these seizures are rare, an ideal detector must generalize to unseen patients from few labeled events. It must also capture most seizures so caregivers can provide lifesaving care quickly while raising few false alarms, which erode trust in the alarm system~\citep{sendelbach2013alarm}.

\vspace{-2mm}
\paragraph{Setup.}
We evaluate on SeizeIT2~\citep{bhagubai2025seizeit2}, which contains multimodal wearable recordings with annotated tonic-clonic seizures. We train and tune models on the 96 patients of its official training partition and evaluate only once on the 29 patients of its official held-out partition, including patients with missing sensors. To simulate online use, we train a detection head on frozen embeddings of causally preprocessed data combined with context embeddings from the preceding 15\,s and 60\,s. Detector thresholds are set to detect at least 95\% of training seizures in patient-wise out-of-fold predictions~\citep{geertsema2018automated}, and all methods are scored at the event level following SzCORE~\citep{dan2025szcore}.
In addition to the SSL baselines, we compare against five domain-specific supervised methods. Three are established EEG-only methods on SeizeIT2: an SVM~\citep{vandecasteele2020visual, bhagubai2025seizeit2}, ChronoNet~\citep{roy2019chrononet}, and the ICASSP 2023 challenge winner SeizFt~\citep{al2023seizft}. We also construct two multimodal baselines: a handcrafted-feature MLP and a naive supervised model, our multimodal backbone trained end-to-end.

\vspace{-2mm}
\paragraph{Results.}
Table~\ref{tab:sz_online_test} shows that \ours{} comes closest to this ideal detector on held-out patients, detecting 21 of 22 tonic-clonic seizures with only 0.34 false alarms per 24\,h, and it is the only method whose operating point falls within the range of clinically validated detectors in the ILAE-IFCN guideline (90--96\% sensitivity, 0.2--0.67 FA/24\,h)~\citep{beniczky2021automated}. Every baseline sacrifices either sensitivity or false alarms. Baselines with comparable sensitivity raise at least 12$\times$ more false alarms (e.g.\ CoMM at 4.24 FA/24\,h), while the baseline with the fewest false alarms (handcrafted MLP) misses over a third of seizures. \ours{} is also the most effective at the patient level, raising no false alarms in 15 of 29 held-out patients, nearly twice as many as any baseline. Although our online evaluation is simulated on retrospective data, our findings suggest that learning shared dynamics can be an effective approach for producing clinically relevant features that generalize to new patients when labels are scarce.
\begin{table}[!h]
\centering
\vspace{4pt} %
\caption{\textbf{Online tonic-clonic seizure detection on the official SeizeIT2 held-out partition.} \ours{} raises the fewest false alarms while detecting 21 of 22 seizures. Parentheses give seizures detected out of the total, and brackets show 95\% patient-bootstrap CIs. FA is false alarms per 24\,h, and FA-free patients is the number of patients with no false alarms.}
\label{tab:sz_online_test}
\setlength{\tabcolsep}{3pt}
\resizebox{\columnwidth}{!}{%
\begin{tabular}{clccc}
\toprule
 & Model & Sensitivity & FA / 24\,h & \shortstack{FA-free\\patients} \\
\midrule
 & SALSA (Ours) & 95\% (21/22){\scriptsize [83\%, 100\%]} & \textbf{0.34}{\scriptsize [0.17, 0.54]} & \textbf{15/29} \\
\midrule
\multirow{7}{*}{\rotatebox[origin=c]{90}{\scriptsize\emph{Self-supervised}}} & CoMM & 91\% (20/22){\scriptsize [71\%, 100\%]} & 4.24{\scriptsize [2.59, 6.31]} & 4/29 \\
 & Pairwise CLIP & 100\% (22/22){\scriptsize [100\%, 100\%]} & 69.65{\scriptsize [53.93, 85.34]} & 1/29 \\
 & LOO-CLIP & 91\% (20/22){\scriptsize [73\%, 100\%]} & 16.43{\scriptsize [11.85, 20.83]} & 1/29 \\
 & SLIP & 91\% (20/22){\scriptsize [73\%, 100\%]} & 20.21{\scriptsize [10.94, 29.59]} & 1/29 \\
 & FOCAL & 95\% (21/22){\scriptsize [82\%, 100\%]} & 9.75{\scriptsize [7.03, 12.52]} & 2/29 \\
 & COCOA & 91\% (20/22){\scriptsize [71\%, 100\%]} & 75.20{\scriptsize [59.31, 92.22]} & 1/29 \\
 & CroSSL & 91\% (20/22){\scriptsize [71\%, 100\%]} & 23.12{\scriptsize [16.86, 30.76]} & 1/29 \\
\midrule
\multirow{5}{*}{\rotatebox[origin=c]{90}{\scriptsize\emph{Supervised}}} & Handcrafted MLP & 64\% (14/22){\scriptsize [25\%, 85\%]} & \underline{0.86}{\scriptsize [0.39, 1.44]} & \underline{8/29} \\
 & Naive supervised & 100\% (22/22){\scriptsize [100\%, 100\%]} & 174.74{\scriptsize [156.16, 195.16]} & 0/29 \\
 & SVM & 91\% (20/22){\scriptsize [73\%, 100\%]} & 4.15{\scriptsize [2.07, 6.90]} & 2/29 \\
 & ChronoNet & 95\% (21/22){\scriptsize [80\%, 100\%]} & 6.03{\scriptsize [3.05, 9.36]} & 2/29 \\
 & SeizFt & 100\% (22/22){\scriptsize [100\%, 100\%]} & 26.00{\scriptsize [19.01, 34.10]} & 0/29 \\
\bottomrule
\end{tabular}
}
\vspace{-1mm} %
\end{table}

\vspace{-3mm}
\section{Ablation Study}

\subsection{Contribution of Each Component}
Table~\ref{tab:ablation} shows that every component improves average performance. 
$\mathcal{L}_{\text{Pred}}$ has the largest effect and removing it reduces average balanced accuracy by 6.5 points, indicating that explicitly modeling dynamics provides a crucial pretraining signal for multimodal wearable time series.
Removing $\mathcal{L}_{\text{Cons}}$ reduces the average balanced accuracy by 3.6 points, with a fairly uniform effect across datasets, indicating that making the selected dynamics consistent across views yields more class-discriminative representations.
Removing the subject prior has a smaller average effect (2.9 points), but its impact depends on the dataset, likely reflecting how much subject-specific variation each recording setup introduces. The largest drop is on Wearanize+, whose overnight at-home recordings vary across subjects in uncontrolled ways. The prior also yields small gains in more controlled settings such as HARMES and SeizeIT2, suggesting that encouraging shared dynamics helps across recording settings.
\begin{table}[htbp]
\centering
\caption{\textbf{Ablation.} Change in linear-probe balanced accuracy relative to the full model (top row) when each component is removed, paired over 5 subject-wise folds. Removing the subject prior corresponds to $\lambda = 0$.}
\label{tab:ablation}
\setlength{\tabcolsep}{3pt}
\resizebox{\columnwidth}{!}{%
\begin{tabular}{lcccc|c}
\toprule
Model & HARMES & Stress-Exercise & Wearanize+ & SeizeIT2 & Avg. \\
\midrule
SALSA & 87.9{\scriptsize$\pm$1.5} & 60.5{\scriptsize$\pm$3.3} & 57.8{\scriptsize$\pm$2.8} & 75.0{\scriptsize$\pm$4.6} & 70.3{\scriptsize$\pm$1.3} \\
\midrule
w/o $\mathcal{L}_{\rm Pred}$ & $-$7.2{\scriptsize$\pm$2.4} & $-$1.5{\scriptsize$\pm$3.9} & $-$11.5{\scriptsize$\pm$4.0} & $-$5.7{\scriptsize$\pm$4.2} & $-$6.5{\scriptsize$\pm$1.8} \\
w/o $\mathcal{L}_{\rm Cons}$ & $-$4.9{\scriptsize$\pm$0.7} & $-$3.5{\scriptsize$\pm$4.2} & $-$3.9{\scriptsize$\pm$1.5} & $-$2.0{\scriptsize$\pm$1.6} & $-$3.6{\scriptsize$\pm$0.8} \\
w/o Subj. Prior & $-$2.4{\scriptsize$\pm$0.8} & $-$0.9{\scriptsize$\pm$3.0} & $-$7.1{\scriptsize$\pm$3.2} & $-$1.0{\scriptsize$\pm$1.9} & $-$2.9{\scriptsize$\pm$0.8} \\
\bottomrule
\end{tabular}
}
\vspace{-1mm} %
\end{table}

\begin{figure}[htbp]
\centering
\includegraphics[width=\columnwidth]{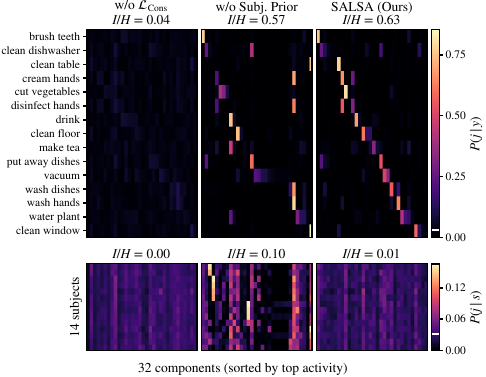}
\caption{\textbf{\ours{} selects dynamics specific to each activity but shared across subjects.} Probability of selecting each of the 32 components on HARMES given the activity, $P(j \mid y)$ (top), and given the training subject, $P(j \mid s)$ (bottom).}
\label{fig:routing}
\vspace{-2mm} %
\end{figure}

\vspace{-3mm}
\subsection{Learning Class-Specific Dynamics with $\mathcal{L}_{\text{Cons}}$}
To understand these ablation effects, we visualize how the learned dynamics relate to each class and subject, $P(j \mid y)$ and $P(j \mid s)$, and quantify each with a normalized mutual information score $I/H$ (0 for uniform selection, 1 when it identifies the class or subject). We focus on HARMES here (Fig.~\ref{fig:routing}).
Without $\mathcal{L}_{\text{Cons}}$, views of the same window are free to select different dynamics, so every class and subject selects components in nearly uniform proportions (left).
Adding $\mathcal{L}_{\text{Cons}}$ makes many activities select dedicated components despite using no labels. However, because subject-specific features are also consistent across views, individual subjects concentrate on their own components (middle).
The subject prior removes this subject information ($I/H$ from 0.10 to 0.01) and further increases class information (0.57 to 0.63), with each activity selecting one or two dedicated components shared across subjects (right).
This suggests that subject-specific features compete with class-specific ones, so removing them should help transfer to new subjects.

\vspace{-3mm}
\subsection{Learning Shared Dynamics Across Subjects with $\lambda$}
\begin{figure}[htbp]
\centering
\includegraphics[width=\columnwidth]{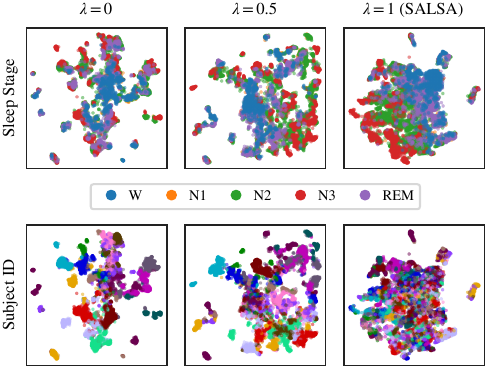}
\caption{\textbf{$\lambda$ reduces subject-specific clusters.} t-SNE of Wearanize+ embeddings colored by sleep stage (top) and subject (bottom).}
\label{fig:tsne_lambda}
\end{figure}

We now test whether the subject prior removes subject information from the learned representations and improves transfer to new subjects. Table~\ref{tab:lambda_compact} reports balanced accuracy and subject decodability (the accuracy of a 20-NN classifier at identifying held-out subjects) as $\lambda$ varies.
Subject decodability generally falls as $\lambda$ increases, most sharply on Wearanize+ and SeizeIT2 from 84.1\% and 82.8\% at $\lambda = 0$ to 47.6\% and 43.2\% at $\lambda = 1$. At the same time, balanced accuracy on these datasets rises by 7.1 and 2.3 points, indicating that this loss of subject identity translates into better cross-subject transfer.
Beyond an intermediate $\lambda$, accuracy can drop, suggesting that an overly strong prior also removes class information and that a moderate $\lambda$ gives the best trade-off.
Fig.~\ref{fig:tsne_lambda} illustrates this on Wearanize+. At $\lambda = 0$ the representation fragments into subject-specific clusters while at $\lambda = 1$ subjects are mixed together and sleep stages occupy shared regions.

\begin{table}[!h]
\centering
\caption{\textbf{Effect of $\lambda$.} Balanced accuracy ($\uparrow$) / subject decodability ($\downarrow$), mean over 5 subject-wise folds. Bold marks the $\lambda$ with the highest balanced accuracy.}
\label{tab:lambda_compact}
\setlength{\tabcolsep}{3pt}
\resizebox{\columnwidth}{!}{%
\begin{tabular}{lccccc}
\toprule
Dataset & $\lambda{=}0$ & $\lambda{=}0.25$ & $\lambda{=}0.5$ & $\lambda{=}1$ & $\lambda{=}2$ \\
\midrule
HARMES & 85.5 / 63.5 & 87.2 / 61.4 & 87.3 / 60.6 & \textbf{87.9 / 60.1} & 86.9 / 61.5 \\
Stress-Exercise & 59.5 / 35.5 & \textbf{61.0 / 28.0} & 60.5 / 25.4 & 58.7 / 24.6 & 58.8 / 28.7 \\
Wearanize+ & 50.7 / 84.1 & 56.4 / 79.8 & 56.5 / 68.1 & \textbf{57.8 / 47.6} & 56.1 / 33.3 \\
SeizeIT2 & 74.0 / 82.8 & 74.4 / 73.9 & 75.0 / 68.7 & \textbf{76.3 / 43.2} & 73.8 / 33.6 \\
\bottomrule
\end{tabular}
}
\end{table}

\vspace{-4mm}
\section{Conclusion}
\vspace{-1mm} %
We introduced \ours{}, which makes shared dynamics an explicit pretraining target for multimodal health time series through a structured predictor over a shared library of components. We show that learning such dynamics yields class-discriminative and label-efficient features that transfer to a clinical seizure detection task on held-out patients. Future work includes scaling \ours{} toward a dynamics-based foundation model for wearables. We hope this work inspires further research on dynamics-based pretraining, and that practitioners consider pretraining with a little bit of \ours{}.

\FloatBarrier %

\bibliography{refs}
\bibliographystyle{icml2026}

\end{document}